\documentclass[11pt,a4paper]{article}
\newcommand{\RunningName}{MXI-Heft}
\newcommand{\RunningTitle}{Outcome-Driven Dexterous Control from Incomplete Intents}
\newcommand{\PaperTitle}{\RunningName: \RunningTitle}
\newcommand{\AuthorNames}[3]{Yang Li#1,#2Wenyuan Sheng#1,#2Hao Zhou,#2Zhehan Li,#2Feng Yan,#2Lin Ma#3,#2Chao Yang#3}
\newcommand{\PaperAuthors}{\AuthorNames{}{\space}{}}
\newcommand{\ProjectURL}{https://mxiteam.github.io/MXI-Heft/}
\newcommand{\ProjectShown}{mxiteam.github.io/MXI-Heft}

\usepackage[left=25mm,right=25mm,top=23mm,bottom=24mm,footskip=12mm]{geometry}
\usepackage{amsmath}
\usepackage{graphicx,booktabs,array,fontspec,unicode-math,caption,titlesec,xcolor,multirow,enumitem,placeins}
\usepackage[skins]{tcolorbox}
\usepackage[unicode,hidelinks,bookmarksnumbered,bookmarksdepth=3]{hyperref}
\hypersetup{pdftitle={\PaperTitle},pdfauthor={\PaperAuthors}}
\titleformat{\section}{\sffamily\bfseries\fontsize{18}{22}\selectfont}{\thesection}{.72em}{}
\titleformat{\subsection}{\sffamily\bfseries\fontsize{13.1}{16}\selectfont}{\thesubsection}{.78em}{}
\titleformat{\subsubsection}{\sffamily\bfseries\fontsize{11.7}{14}\selectfont}{\thesubsubsection}{.78em}{}
\titlespacing*{\section}{0pt}{24pt}{3pt}
\titlespacing*{\subsection}{0pt}{19pt}{7pt}
\titlespacing*{\subsubsection}{0pt}{10pt}{5pt}
\newcommand{\equalmark}{\textsuperscript{*}}
\newcommand{\corrmark}{\textsuperscript{\dag}}
\definecolor{ours}{HTML}{1F3C88}
\definecolor{dexify}{HTML}{D98C2B}
\definecolor{base1}{HTML}{8A94A6}
\definecolor{base2}{HTML}{B7A6C9}
\definecolor{contact}{HTML}{2A8C82}
\definecolor{intent}{HTML}{B08B4F}
\definecolor{intentfill}{HTML}{F3EBDD}
\definecolor{trainonly}{HTML}{6B6F7A}
\definecolor{trainfill}{HTML}{F1F2F5}
\definecolor{oursfill}{HTML}{E3E8F4}
\definecolor{decoderfill}{HTML}{CFD9EF}
\definecolor{ink}{HTML}{1A1A1A}
\definecolor{ink2}{HTML}{5B6270}
\definecolor{rule}{HTML}{D5D9E0}
\definecolor{shade}{HTML}{EEF0F3}
\definecolor{hand}{HTML}{8D939C}
\definecolor{target}{HTML}{707070}
\colorlet{accent}{ours}
\definecolor{panel}{HTML}{F1F5FB}
\newcommand{\makemasthead}{\begingroup\noindent
  {\sffamily\bfseries\fontsize{30}{30}\selectfont\color{accent}\RunningName}\hfill
  \raisebox{.6mm}{\includegraphics[height=5mm]{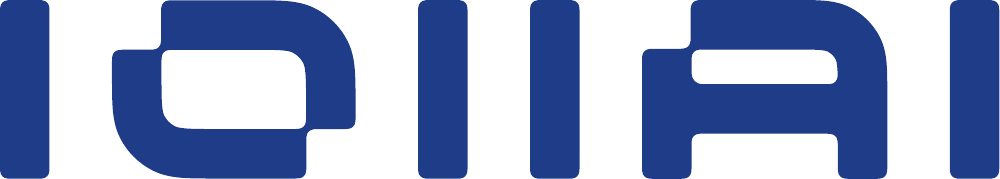}}\par
  \vspace{7pt}\noindent
  {\sffamily\bfseries\fontsize{17.75}{21}\selectfont\RunningTitle\par}
  \vspace{8pt}\noindent
  {\fontsize{10.8}{14}\selectfont
    \AuthorNames{\equalmark}{\enspace}{\corrmark}\par}
  \vspace{1pt}\noindent
  {\footnotesize\color{ink2}\equalmark\,Equal contribution\quad\corrmark\,Corresponding authors\hfill
    Project page: \href{\ProjectURL}{\ProjectShown}\par}
  \vspace{11pt}
  \endgroup}
\newcommand{\NextTopic}{\par}

\newif\ifinlinebox

\DeclareCaptionFont{papercap}{\rmfamily\fontsize{10.4}{13}\selectfont}
\newcommand{\paperfigure}[3]{\ifinlinebox
  \par\begin{minipage}{\linewidth}\centering
  \IfFileExists{figures/#1.pdf}{\includegraphics[width=\linewidth]{figures/#1.pdf}}{#3}\par
  \captionof{figure}{#2}\label{fig:#1}
  \end{minipage}\par
  \else
  \begin{figure}[htbp]\centering
  \IfFileExists{figures/#1.pdf}{\includegraphics[width=\linewidth]{figures/#1.pdf}}{#3}\par
  \caption{#2}\label{fig:#1}
  \end{figure}
  \fi}
\newcommand{\tableopen}[2]{\ifinlinebox\par\begin{minipage}{\linewidth}\captionof{table}{#2}\else\begin{table}[htbp]\caption{#2}\fi
  \label{tab:#1}\centering\sffamily}
\newcommand{\tableclose}{\bottomrule\end{tabular*}\ifinlinebox\end{minipage}\par\else\end{table}\fi}
\newenvironment{resulttable}[3]{\tableopen{#1}{#2}
  \fontsize{10.9}{13.2}\selectfont\begin{tabular*}{\linewidth}{@{\extracolsep{\fill}}#3@{}}\toprule
}{\tableclose}

\newcommand{\model}{Heft}
\newcommand{\modelC}{\model{}-C}
\newenvironment{paperabstract}{\par\noindent\begin{tcolorbox}[enhanced,frame hidden,boxrule=0pt,boxsep=0pt,colback=panel,arc=1.83mm,
    left=0pt,right=0pt,top=0pt,bottom=9pt,width=\linewidth]\noindent\includegraphics[width=\linewidth]{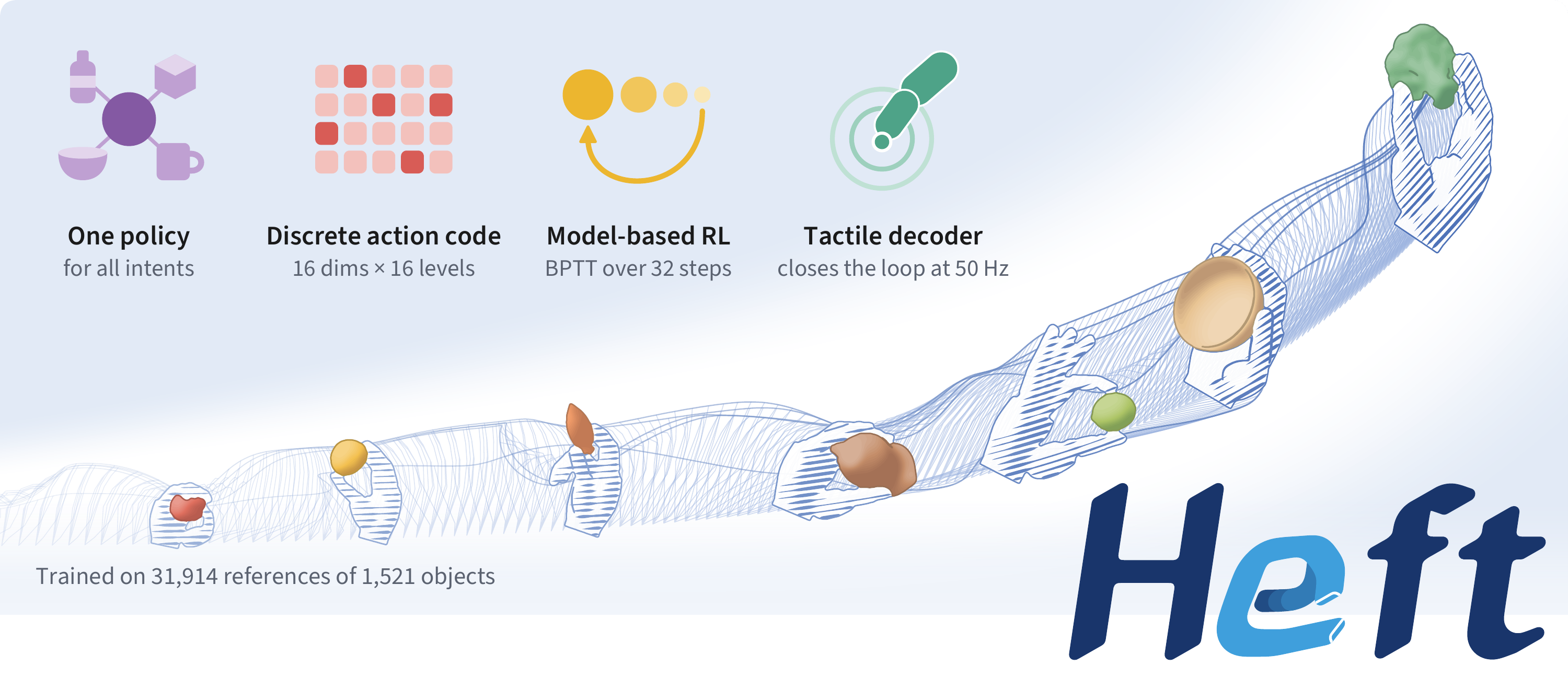}\par\vspace{-1.6mm}\leftskip=3.7mm\rightskip=3.7mm
  {\noindent\sffamily\bfseries\color{accent}Abstract\par}\vspace{3pt}\small\noindent\ignorespaces}{\par\end{tcolorbox}\par}
\titleformat{\paragraph}[runin]{\sffamily\bfseries}{}{0pt}{}
\titlespacing*{\paragraph}{0pt}{7pt}{.6em}

\newcommand{\intent}{g_t}                 \newcommand{\refwin}{x^{\star}_{t:t+L}}   \newcommand{\hist}{h_t}                   \newcommand{\code}{z_t}                   \newcommand{\crRate}{\textup{CR}}

\begin{document}
\makemasthead
\begin{paperabstract}
A dexterous intent never specifies how the fingers should contact the object, often omits the finger motion, and is accompanied by an object state that is refreshed intermittently and with error.
We argue that a dexterous controller should be trained and judged by what happens to the object, so that it completes what the intent leaves out.
We present \model{}, a single tactile policy that encodes a hand--object intent as a discrete action code and closes the feedback loop at every control step using proprioception and touch.
\model{} is trained through a learned world model that predicts per-link contact forces, with a return defined on the object that extends beyond the end of the intent.
Across 939 held-out references on the 22-joint Sharpa Wave hand in simulation, \model{} completes 53.6\% of the intents, compared with 31.3\% for Dexify, the strongest of three generalist trackers, and 33.9\% versus 4.1\% on in-hand reorientation, although Dexify scores higher on a coarse tracking criterion.
Without finger trajectories, \model{} still completes 38.6\%, exceeding Dexify with full intents.
When the object state is refreshed only every 16 to 50 steps and corrupted by noise, \modelC{}, a variant trained on such states, completes 31.4\%, compared with 8.2\% for \model{}.
These results indicate that completion requires allowing the fingers to deviate from the command and training the controller on the state it receives at deployment.
\end{paperabstract}

\setlength{\parskip}{.5\baselineskip}

\section{Introduction}

Human hand motion is recorded at scale and retargeted into hand--object references, and learned planners increasingly output hand and object motion; either could command a dexterous robot hand.
Such an intent is incomplete in three ways.
It never specifies contact: it describes how the hand and the object move, not which fingers support the object, how hard they press or how support shifts, and because contact dynamics are local and change abruptly~\cite{suh2025contacttrust}, the same joint targets lead to different object states depending on where and how hard the fingers touch.
It often omits or misstates the finger motion: closely spaced fingers hide each other and the object from capture~\cite{liang2026dextercap,bytedance2025grdexter}, and retargeted fingers carry kinematic residuals that break contact if replayed verbatim.
Finally, the object state that it refers to arrives late and noisy: perception refreshes the object pose less often than the hand is controlled, and vision-language-action (VLA) models replan only once per chunk of actions~\cite{intelligence2025pi05,zhou2026touchwam}.

Generalist hand--object trackers execute such references in physics~\cite{liu2025dextrack,lee2026flashdexretarget,wang2026dexify,yang2026dexmimicanything}.
They treat the reference as the target: their actions are residuals on the reference joints or are rewarded for staying close to them, most are judged by how closely the hand and the object follow the reference until it ends~\cite{li2025maniptrans,lee2026flashdexretarget,wang2026dexify}, and they read a fresh hand--object state at every step.
This conflates transport, where the wrist carries the object, with in-hand manipulation, where the fingers must deviate from the command, and it leaves a tracker without a finger trajectory or a fresh state outside its design.
Object-centric controllers take the opposite approach and plan hand motion from an object goal or trajectory~\cite{dasari2023pgdm,chen2024objectcentric,liu2026gott}.
They must then choose the wrist motion and the grasp themselves, although a reference usually provides the wrist motion, which transfers from human to robot hands more reliably than the finger motion~\cite{chen2024objectcentric}, and an object-centric policy given no hand reference can adopt unnatural finger postures and lose the object trajectory~\cite{yang2026dexmimicanything}.

We study how to use a reference without obeying it.
Our controller keeps the wrist and object motion of the reference, while the finger reference may be missing or be corrected by feedback during execution; generalist trackers, which receive the same reference, are therefore our main baselines.
Like a whole-body controller beneath an upper-level model~\cite{luo2025sonic}, it follows the intent it is given at every step; unlike such a controller, its success is defined on the object.
We therefore train and judge the controller by what happens to the object, during the motion and after it ends, and let it complete what the intent leaves out: it chooses contact from touch and proprioception, deviates from an imprecise finger command, operates without one and, when trained for it, tolerates a stale, noisy object state (Fig.~\ref{fig:teaser}).

\paperfigure{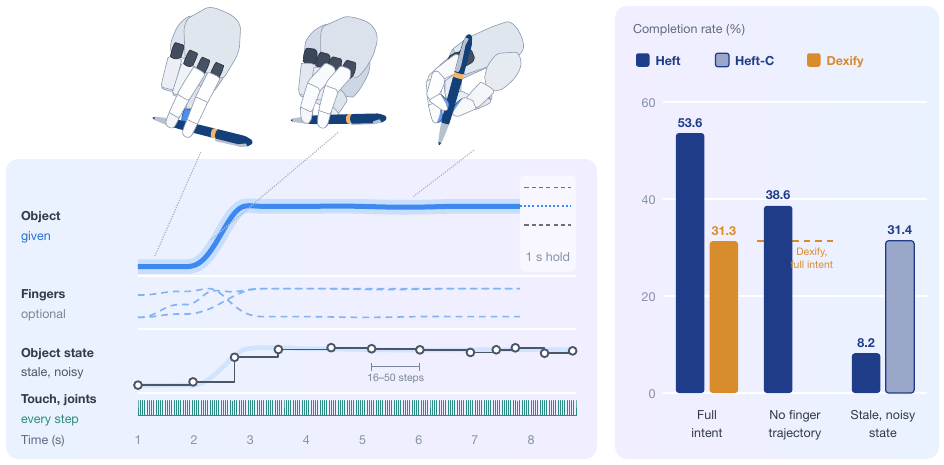}{What a dexterous controller is given, and how often it completes the manipulation. Left, for a Sharpa hand picking up a pen: the intent specifies the object (thick: intended pen tilt) and the wrist, the finger trajectory is optional (dashed), and the object state arrives only every 16 to 50 steps with error (open circles: refreshes; light: true tilt), while touch and joint positions arrive at every step. Completion is judged on the object over the 1\,s hold after the last frame (grey dashes: 20\textdegree{} tolerance). Right: completion rate on held-out references; dashed: Dexify given the full intent.}{}
\medskip

We present \model{}, one policy trained on 31,914 references of 1,521 objects from nine sources for the 22-joint Sharpa Wave hand~\cite{lin2026poise}, which grasps, transports, places and reorients objects in hand.
Three choices follow from the objective.
The intent reaches the finger targets only through a discrete action code, so the fingers can deviate from the command or operate without it.
A feedback decoder reads proprioception and touch at every step, so the controller closes the contact loop between updates of the intent; it learns through a world model that predicts the contact force on every hand link and converts it into touch during imagined rollouts.
The return is defined on the object and continues for one second after the reference ends, so the policy is trained for completion rather than for tracking.
A second configuration, \modelC{}, uses the same networks and recipe but reads the hand--object state only once every 16 to 50 steps, with noise.

Evaluating against PPO, SuperMimic and Dexify on 939 held-out references (81\% transport, 19\% in-hand), we make three contributions:
\begin{itemize}
  \item We formulate dexterous control as completing an intent that leaves out contact, finger motion or a fresh state, judged on the object: the completion rate (CR) requires the object to end at the intended pose and stay there, and it ranks controllers in the opposite order to the tracking criterion (SR-MT) used for retargeting (Section~\ref{sec:problem}, Fig.~\ref{fig:overview}a).
  \item Given the full intent, \model{} completes 53.6\% of held-out references, compared with 31.3\% for Dexify, and 33.9\% versus 4.1\% in hand. The in-hand lead requires deviating from the finger command and reading touch, and the lead persists under changed contact physics (Sections~\ref{sec:main} and~\ref{sec:why}).
  \item Given less, \model{} without finger trajectories completes 38.6\%, more than Dexify with them, losing little in hand and most where it must first grasp an object from the table. Under a stale, noisy object state only \modelC{}, trained on such states, retains most of its completion rate (31.4\% versus 8.2\%), while in-hand precision under noisy states remains open (Sections~\ref{sec:nofinger} and~\ref{sec:chunked}).
\end{itemize}

\section{Related Work}\label{sec:related}

\paragraph{Tracking and object-centric control.}
ManipTrans~\cite{li2025maniptrans}, SPIDER~\cite{pan2025spider}, DexMachina~\cite{mandi2025dexmachina} and ConTrack~\cite{liang2026contrack} optimize each clip separately and must be rerun for every new one.
Generalist trackers train one policy for all clips, with model-free reinforcement learning in DexTrack~\cite{liu2025dextrack}, FlashDexRetarget (FDR)~\cite{lee2026flashdexretarget} and DexMimic~\cite{luo2026dexmimic}, or through a learned world model in Dexify~\cite{wang2026dexify}, which turns tens of thousands of human clips into executable trajectories, and DexMimicAnything~\cite{yang2026dexmimicanything}, which learns in-hand skills that transfer to a real hand.
They read the full reference and a fresh object state at every step, and most are judged by how closely the hand and the object follow the reference until it ends; DexMimicAnything judges the object alone, but frame by frame and without a hold after the reference.
Object-centric controllers instead take an object goal or trajectory, sometimes with a pre-grasp or a reach specification, and choose the wrist and fingers themselves~\cite{dasari2023pgdm,chen2024objectcentric,luo2024omnigrasp,liu2026gott,kedia2026simtoolreal}; in-hand reaching to arbitrary object poses, as in POISE on the Sharpa Wave hand~\cite{lin2026poise}, is the fixed-wrist case.
They need no hand reference, but an object-centric policy given none can adopt unnatural finger postures and lose the object trajectory~\cite{yang2026dexmimicanything}.
\model{} combines the interface of the former with the objective of the latter: it keeps the wrist and object trajectories of the reference, learns from full hand--object references, treats the finger trajectory as optional and is judged by whether the object ends at its target and stays there.

\paragraph{Action representations.}
Finite scalar quantization (FSQ)~\cite{mentzer2023fsq} replaces the learned codebook of VQ-VAE~\cite{vandenoord2017vqvae} with a fixed grid.
In character control, skill embeddings~\cite{peng2022ase}, motion priors distilled from a universal tracker~\cite{luo2024pulse} and masked motion inpainting~\cite{tessler2024maskedmimic} give higher-level policies a compact interface to a low-level controller, scaled to humanoid whole-body control by SONIC~\cite{luo2025sonic}; discretized actions also serve behavior generation~\cite{lee2024vqbet} and VLA models~\cite{pertsch2025fast}.
For dexterous hands, unified action spaces~\cite{casas2026uhas}, cross-hand latent actions~\cite{jiang2026xlvla} and unified hand slots~\cite{zhou2026touchwam} map different hands into one representation.
\model{} encodes each reference window into an FSQ code and leaves contact to a feedback decoder.

\paragraph{Touch and proprioception in dexterous control.}
Policies trained with heavy randomization adapt to object properties from proprioceptive histories~\cite{openai2018dexterous,qi2022hora}; a proprioceptive world action model estimates object orientation from hand motion on the Sharpa hand~\cite{feng2026pwam}, and a blind grasp reflex grasps without vision~\cite{alexiev2026blindgrasp}.
Touch enables in-hand rotation without vision~\cite{yin2023rotating}, improves it when fused with vision and proprioception~\cite{qi2023rotateit}, and, anchored to the hand's geometry, makes policies on the Sharpa hand more robust~\cite{huang2025sata}; tactile foundation models predict future touch~\cite{zhou2026touchworld}.
Most of these works address one skill or one sensor.
Among generalist trackers, contact enters the model rather than the policy: Dexify encodes contact geometry in its world model and DexMimicAnything predicts contact with an auxiliary head.
TacMimic~\cite{liu2026tacmimic} propagates predicted contact forces through imagined rollouts but uses touch only in training, for pen spinning.
\model{} uses predicted per-link forces in imagination and as tactile input, and reads touch at every step during execution, in one policy across many references.

\paragraph{World models and differentiable simulation.}
Learning behavior inside a learned model goes back to Dreamer~\cite{hafner2020dreamer,hafner2023dreamerv3}.
Analytic gradients from differentiable simulators can speed up policy learning~\cite{xu2022shac,georgiev2024ahac}, but contact makes them noisy or biased~\cite{suh2022differentiable}.
SuperMimic~\cite{liao2026supermimic} fits a differentiable world model to simulator transitions and trains the policy by backpropagation through imagined rollouts, with a critic beyond the horizon; Dexify and DexMimicAnything adapt this recipe to hand--object tracking.
\model{} follows the same recipe with a world model that predicts per-link contact forces, which feed the policy's tactile input during imagination.

\paragraph{Sources of intent.}
Upper-level models run more slowly than control.
Helix places a visuomotor policy running at 200\,Hz beneath a vision-language model running at 7--9\,Hz~\cite{figure2025helix}, and the world action model GR00T~2 takes a median of 153\,ms to predict an action chunk for a robot with Sharpa hands, which the robot's own controller executes while the next chunk is computed~\cite{nvidia2026gr00t2}.
For dexterous hands, VLA models predict chunks of joint targets~\cite{black2024pi0,intelligence2025pi05,bytedance2025grdexter,zhang2026dexora,zhu2026highdof}, some imagine contact in a latent space~\cite{fu2026decal}, and world action models predict future video~\cite{nvidia2026gr00t2,zhao2026dexwam} or touch~\cite{zhou2026touchwam} with the actions.
Real-time chunking hides inference latency between chunks~\cite{black2025rtc,black2025trainrtc}, while the actions inside a chunk stay fixed; TouchWAM's tactile reflex corrects them when measured and predicted touch differ~\cite{zhou2026touchwam}.
Human data reach these models through capture interfaces matched to the robot hand~\cite{chi2024umi,xu2025dexumi,chen2026dexvitac}, through pre-training on human video~\cite{bytedance2025grdexter,zhao2026dexwam,nvidia2026gr00t2}, or through physics-based conversion into executable robot data~\cite{yu2026dexengine,wang2026dexify}.
A controller beneath such a model receives a hand--object state that is refreshed once per chunk or per perception update; \modelC{} is trained for this case.

\NextTopic
\section{Completing an Incomplete Intent}\label{sec:problem}

\subsection{One policy for all intents}\label{sec:onepolicy}
We seek one controller for the manipulation a hand performs, rather than one policy per skill.
This is possible because hand behavior is low-dimensional at the level of intent: human grasps vary along a few postural synergies while contact forces adapt locally~\cite{santello1998synergies}, and shared action spaces represent the motions of different hands and tasks together~\cite{casas2026uhas,jiang2026xlvla}.
We therefore compress every intent into a low-dimensional discrete code and let one feedback policy turn that code into contact (Section~\ref{sec:encoder}).
The policy covers the set of intents a hand must complete and supplies fine adjustments and contact forces within it by feedback, rather than learning each motion separately; any source that can produce a hand--object reference can command it, the reference acting as a prompt to one policy.

At control step $t$, let $s_t$ be the state of the hand, the object and their contact, $o_t$ the controller's observation and $a_t$ its joint position targets.
An upper-level source supplies an intent $g_t$, and the controller is a policy
\begin{equation*}
a_t\sim\pi(\,\cdot\mid g_t,\,h_t\,),\qquad h_t=(o_{t-H+1:t},\,a_{t-H:t-1}),
\end{equation*}
run at every control step.
In this paper the intent is a window of a hand--object reference, $g_t=\refwin$, sampled at 50\,Hz; each $x^\star$ holds the wrist pose, the pose of one rigid object and, optionally, the finger joint positions.
We call the finger part of the intent the finger command, and its course over the window the finger trajectory.
The observation $o_t$ contains joint positions $q_t$ and tactile readings $f_t$, and $a_t$ are absolute position targets for the 22 finger joints of the Sharpa Wave hand and for the wrist.
Retargeting is the special case in which the finger trajectory is given, the object state is fresh and the controller is judged by how closely it follows the reference.

\subsection{Kinds of intent}\label{sec:state}
Intents differ in what they ask of the hand and in what they leave out; references from nine sources represent them (Section~\ref{sec:data}).
By motion, they fall into two regimes.
In \emph{in-hand} references the wrist is fixed and the fingers move the object, as in reorientation to a target pose~\cite{lin2026poise}.
In \emph{transport} references the wrist moves, and the fingers must keep the grasp while the hand accelerates, turns and places the object.

By completeness, an intent leaves out up to three things.
First, it specifies motion, not contact: which fingers support the object, how hard they press and how support shifts are left to $\pi$.
This holds for every reference, so we score both the motion and the final hold.
Second, the finger trajectory may be missing (Section~\ref{sec:nofinger}).
Third, the object state that the intent is related to may be stale and noisy.
A source that observes the hand at step $t_k$ supplies a hand--object estimate $\hat y_{t_k}$ that holds until its next refresh at $t_{k+1}$, and between refreshes the controller receives
\begin{equation*}
a_t\sim\pi(\,\cdot\mid g_t,\,\hat y_{t_k},\,t-t_k,\,h_t\,),\qquad t_k\le t<t_{k+1}.
\end{equation*}
The history $h_t$ is still updated at every step, so the loop over proprioception and touch stays closed, but how the object has moved since $t_k$ reaches $\pi$ only through $h_t$.
We study two settings.
With a \emph{fresh} state, $t_{k+1}=t_k+1$: the estimate holds the current object pose, and $o_t$ also contains the object point cloud $P_t$ at the current simulated pose, as in Dexify~\cite{wang2026dexify}.
With a \emph{stale} state, each interval $t_{k+1}-t_k$ is drawn between 16 and 50 steps (0.32 to 1\,s), the lower end equal to the 16 actions TouchWAM executes per chunk~\cite{zhou2026touchwam}.
The estimate $\hat y_{t_k}$ then holds the finger joints, the wrist pose and the object pose at $t_k$, with one draw of perception noise per refresh, and the point cloud is computed at the object pose in $\hat y_{t_k}$ rather than at the current one.
The reference itself still advances at 50\,Hz between refreshes, so this setting isolates a stale, noisy state estimate rather than an open-loop action plan.

\subsection{Completion criteria}\label{sec:criteria}
A tracking controller minimizes $\sum_t d(s_t,x^\star_t)$ along a rollout $\tau=(s_0,a_0,s_1,\dots)$.
We judge the controller instead by a completion indicator $S(\tau,g)\in\{0,1\}$, whether the object ended as intended and stayed there, and the controller may leave the reference when that serves the outcome: a grasp can track the reference closely and still slip after the reference ends.
Each trial executes one reference once, and we report the share of references that meet each criterion.
Errors are measured in world coordinates.
\begin{description}[leftmargin=0pt,labelsep=.5em,itemsep=2pt,font=\sffamily\bfseries]
  \item[Tracking (SR-MT).] Mean object errors of at most 3\,cm and 30\textdegree{} after the first 0.25\,s of the reference, with rotation measured without symmetry folding, and mean errors of at most 6\,cm over the five fingertips and 8\,cm over ten hand keypoints. This is the strictest criterion used by ManipTrans, FDR and Dexify~\cite{li2025maniptrans,lee2026flashdexretarget,wang2026dexify} and does not include the post-reference hold.
  \item[No drop (ND).] The grasp is never lost, the object never leaves the workspace and no hand-over is rejected, including during the hold (exact tests in Appendix~\ref{app:failures}).
  \item[Completion rate (CR).] No failure of any kind, including an early stop when the object strays more than 15\,cm from the reference, and throughout the second after the last reference frame the object stays within 2\,cm and 20\textdegree{} of the final reference pose.
\end{description}
Non-finite errors count as failures.
CR is the completion indicator $S$ of this paper.
SR-MT judges motion retargeting and gates the hand as well as the object; CR judges only the object, more tightly and after the motion.
We also report object accuracy over the reference trajectory alone: mean-error pass rates at 3\,cm / 30\textdegree{} and 2\,cm / 20\textdegree{}, the median object position error on non-dropped clips, and the threshold-free surface-point AUC10 (Appendix~\ref{app:results}).

\NextTopic
\section{Method}\label{sec:method}

\subsection{Overview}
At each control step, the encoder $E$ compares the intent $\intent$ with the current hand and object and produces an action code $\code$.
The feedback decoder $D$ uses this code and the control history $\hist$ to set the joint targets $a_t$ (Fig.~\ref{fig:architecture}):
\begin{equation*}
\code=\mathrm{FSQ}\bigl(E(\intent,\hat y_t)\bigr),\qquad a_t=D(\code,\hist,P_t),
\end{equation*}
where $\hat y_t$ is the hand--object estimate the reference is related to and $P_t$ are the object inputs of the decoder.
Only $E$ and $D$ run at inference.
During training, a world model $W$ predicts how each action changes the state and the forces on the hand.
These forces supply touch for the next decision.

Three choices follow from Section~\ref{sec:problem}.
First, the intent reaches $D$ only through a finite code, so $D$ can deviate from an imprecise finger command, or operate without one, when the outcome requires it (Section~\ref{sec:encoder}).
Second, $D$ reads proprioception and touch at every step, so it chooses contact itself and closes the loop between two updates of the intent; the world model supplies touch during training as well (Sections~\ref{sec:decoder} and~\ref{sec:worldmodel}).
Third, the return is defined on the object and continues after the reference ends, so the policy is trained for completion rather than for tracking (Section~\ref{sec:learning}).
\modelC{} uses the same networks and training recipe and differs only in what it reads about the hand and object (Section~\ref{sec:stale-training}).
\paperfigure{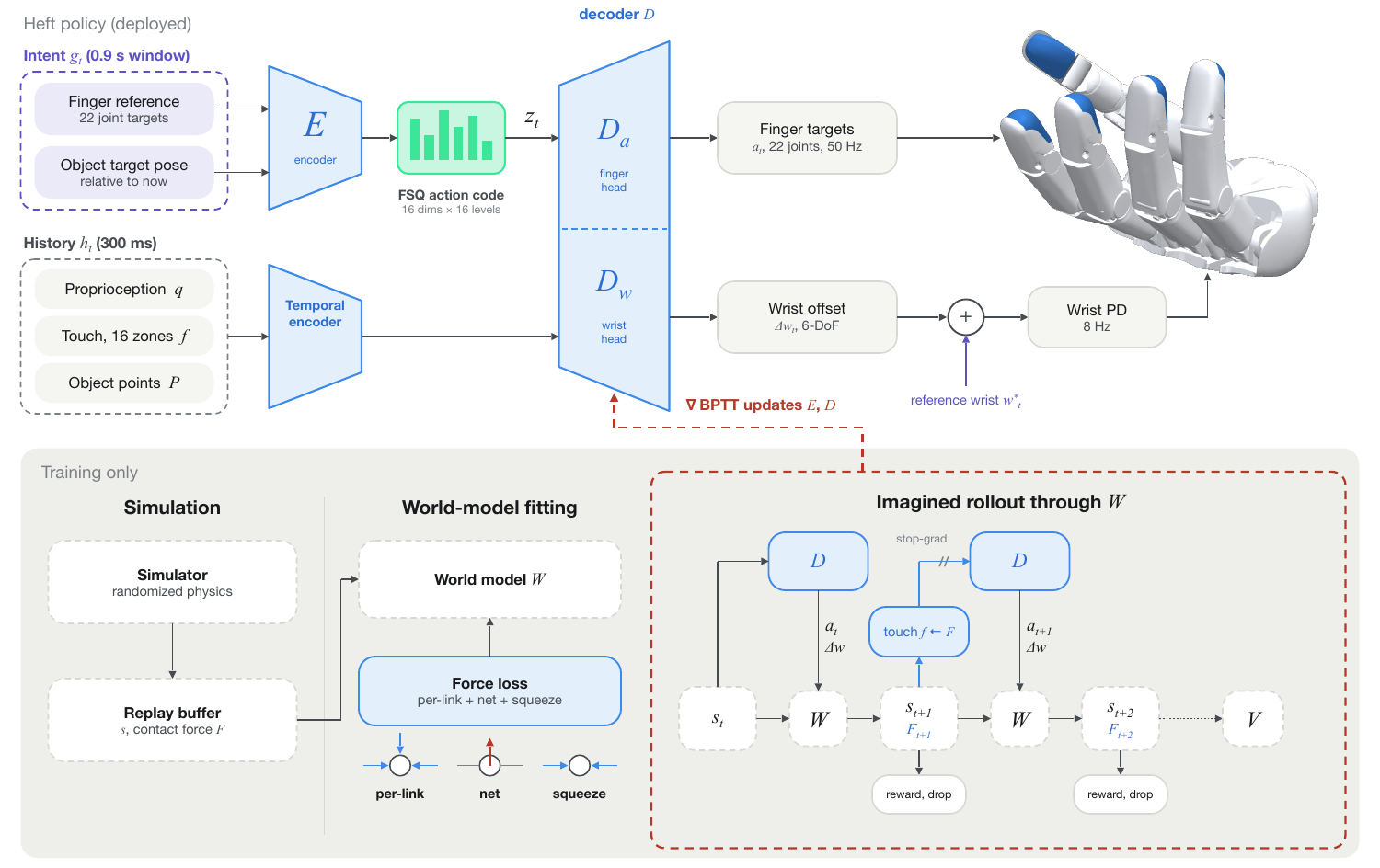}{Overview of \model{}. Top, deployed: the encoder $E$ maps the intent $g_t$ to an FSQ code $z_t$; the decoder reads $z_t$ and the history $h_t$ and sets the finger targets ($D_a$) and a wrist offset added to the reference wrist $w^\star_t$ ($D_w$). Bottom, training only: $E$ and $D$ learn through rollouts imagined in the world model $W$, with touch computed from its predicted forces.}{}

\subsection{Reference encoding and action code}\label{sec:encoder}
The encoder gives the intent a single, bounded path to the finger targets.
It samples a lookahead window of reference frames (Table~\ref{tab:configuration}), each containing the finger command and its velocity, wrist motion and object pose, and appends the current object pose, the finger command error and the object pose error (expressed in the palm frame for a moving wrist).
During training we perturb the object pose error with temporally correlated AR(1) noise ($\phi=0.95$) shared across the window.
An MLP followed by finite scalar quantization (FSQ)~\cite{mentzer2023fsq}, a fixed-grid alternative to the learned codebook of VQ-VAE~\cite{vandenoord2017vqvae}, bounds and discretizes the latent code with straight-through gradients; auxiliary heads reconstruct the finger window and object pose error from $\code$ (weights 0.1 and 0.05) to keep the code informative.
The finger decoder never reads the reference: $\code$ is the only channel through which the intent reaches the finger targets, forming a compact bottleneck that can also serve as an interface for upper-level sources, as skill embeddings do for character and humanoid control~\cite{luo2024pulse,luo2025sonic}.

\subsection{Feedback decoder}\label{sec:decoder}
The decoder closes the contact loop at every step.
It combines $\code$ with a short control history of joint positions and velocities, previous targets, wrist motion and multi-region tactile readings (Table~\ref{tab:configuration}).
For the current frame, $D$ also receives palm-frame object surface points with normals and per-link geometric features (distances and surface normals from all 26 hand bodies to the object surface), computed from the simulated pose and collision geometry without noise as in Dexify.
Causal temporal convolutions encode the history (sharing one touch network across fingers), a point network encodes the surface points, and an MLP fuses the encodings.

The finger branch $D_a$ maps its output affinely onto the joint ranges and clips it to produce absolute position targets for all 22 finger joints, while an auxiliary head predicts the unobserved object pose error and physical parameters (weights 0.2 and 0.1).
For moving-wrist references, a separate branch $D_w$ reads $\code$, the history and object inputs through its own encoders and outputs a 6-DoF wrist offset tracked by a Cartesian PD controller (Table~\ref{tab:configuration}),
\begin{equation*}
w_t=w^\star_{t+1}+b\odot\tanh\bigl(D_w(\code,\hist,P_t)\bigr),\qquad b=(0.1\,\mathrm{m},0.1\,\mathrm{m},0.1\,\mathrm{m},1\,\mathrm{rad},1\,\mathrm{rad},1\,\mathrm{rad}),
\end{equation*}
without passing the offset to $D_a$.

\subsection{Contact-force world model}\label{sec:worldmodel}
Touch must also reach the policy while it learns in imagination.
As in SuperMimic and Dexify~\cite{liao2026supermimic,wang2026dexify}, we fit a world model to simulator transitions and train the policy through it; unlike them, the model also predicts the contact force on every hand body.
Given $s_t$ and $a_t$, an MLP world model $W$ (Table~\ref{tab:configuration}) predicts the next state $s_{t+1}$, the contact force $F_{t+1}$ on each of the 26 hand bodies and the joint torques $\tau_{t+1}$.
Besides the state and action, it reads the current contact forces and contact points, the physical parameters and external wrench of the episode, link distances, surface normals, table clearance, and a 16-dimensional object descriptor encoded from surface points, normals and physical properties.
We fit $W$ on 8-step replay windows with
\begin{equation*}
\mathcal{L}_W=\mathcal{L}_s+0.5\,\mathcal{L}_F+0.5\,\mathcal{L}_{\mathrm{net}}+0.1\,\mathcal{L}_\tau,
\end{equation*}
where $\mathcal{L}_s$ is the error of the next state, $\mathcal{L}_F$ the error of the per-body forces, $\mathcal{L}_{\mathrm{net}}$ the error of the net force on the object and of the internal squeeze between the fingers, and $\mathcal{L}_\tau$ the error of the torques.

To compute $f_{t+1}$, we sum the force vectors in each tactile region, take the magnitude and compress it logarithmically,
\begin{equation*}
f^{(r)}_{t+1}=\min\Bigl(1,\ \log\bigl(1+\bigl\|\textstyle\sum_{l\in r}F^{\,l}_{t+1}\bigr\|\bigr)\big/\log\bigl(1+F^{(r)}_{\max}\bigr)\Bigr),
\end{equation*}
with $F^{(r)}_{\max}$ of 30\,N for fingertip regions and 20\,N for the others, the same map as for simulated touch.
We append the readings to the history for the next call to $D$.
The wrist follows the same PD controller in closed form, so gradients from the object reward also reach $D_w$.

\subsection{Policy learning}\label{sec:learning}
We train the policy for completion on the object.
We unroll the policy in the fixed world model $W$ for $H=32$ steps from replay states and minimize
\begin{equation*}
\mathcal{L}_\pi=-\,\mathbb{E}\Bigl[\sum_{k=0}^{H-1}\gamma^k\rho_k\,r_{t+k}+\gamma^H\rho_H\,V(s_{t+H})\Bigr]+\mathcal{L}_{\mathrm{aux}},\qquad \rho_k=\prod_{j<k}\bigl(1-d_{t+j}\bigr),
\end{equation*}
by backpropagation through time with a value beyond the horizon, as in SHAC~\cite{xu2022shac} and SuperMimic~\cite{liao2026supermimic}, where $d_t$ is the step failure probability and $\mathcal{L}_{\mathrm{aux}}$ collects the auxiliary losses above (hyperparameters in Table~\ref{tab:configuration}).
A value network $V$ estimates the return beyond the rollout from the true state, physical parameters, object geometry and future tracking errors, trained with $\lambda$-returns on imagined rollouts and 16-step windows of recent simulated rollouts.

Rewards include object pose and velocity tracking, object point cloud matching, fingertip grasp and support, and penalties for abrupt changes in the targets (Appendix~\ref{app:training}).
Training episodes continue for one second after the reference ends.
The target stays at the final pose, so slip during this second still costs reward.
This trains the policy on the same hold interval that determines \crRate{}.
Episodes end on the failure tests of Appendix~\ref{app:failures} and start at random points, weighted towards parts of references with low return.

We randomize object and contact physics, joint drives and observation and tactile noise, and apply external pushes, also during imagination, increasing their strength during training (Appendix~\ref{app:training}).
We train with 4,096 parallel environments on four GPUs and report the policy after 216 million environment steps (Table~\ref{tab:configuration}), evaluating an exponential moving average of its weights.

\subsection{Training on stale, noisy states}\label{sec:stale-training}
\modelC{} differs from \model{} only in what it reads about the hand and the object.
In the encoder, all relative errors and the current object pose are computed against the last estimate $\hat y_{t_k}$, with one pose-noise draw per refresh; the reference window still advances at every step, and each frame carries the normalized state age $(t-t_k)/49$.
In the decoder, the object points and link features are computed from the current finger joints and the object pose in $\hat y_{t_k}$, so between refreshes they change only with the motion of the hand; both branches also receive the state age, while proprioception and touch stay current.
During training the refresh interval is redrawn between 16 and 50 steps at every refresh and each episode starts at a random phase; gradients do not pass through $\hat y_{t_k}$, and the value network still reads the current state.

\subsection{Training data}\label{sec:data}
We train on 31,914 Sharpa Wave references from nine sources (Fig.~\ref{fig:sources}; Table~\ref{tab:sources} in Appendix~\ref{app:training}): the native Sharpa trajectories of POISE~\cite{lin2026poise}, human demonstrations that DexEngine~\cite{yu2026dexengine} and Dexify~\cite{wang2026dexify} convert, Sharpa demonstrations from DexArena~\cite{ping2026dexarena} and DexHOI~\cite{cui2026dexhoi}, and human datasets we retarget ourselves, OakInk2~\cite{zhan2024oakink2}, HOT3D~\cite{banerjee2025hot3d} and TACO~\cite{liu2024taco}.
We assign POISE 12\% of the sampling probability and divide the remainder among the other sources in proportion to their clip counts.

\paperfigure{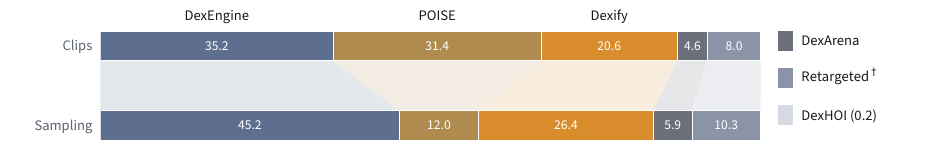}{Share of clips and of sampling probability by source (\%). Retargeted$^\dagger$: OakInk2, HOT3D and TACO.}{}
\medskip
\begin{resulttable}{configuration}{\model{} configuration on Sharpa Wave}{ll}
\textbf{Item} & \textbf{Value} \\
\midrule
Finger joints & 22, absolute position targets \\
Wrist & own branch, offset up to 10\,cm / 1\,rad, PD at 8\,Hz \\
Control / physics & 50 Hz, 4 substeps (MuJoCo Warp) \\
Reference window (encoder) & 10 frames over 0.9 s \\
Reference window (critic) & 13 future frames over 1.0 s \\
Proprioceptive history & 15 frames (300 ms) \\
Tactile input & 16 regions (3 per finger, palm) \\
Object input (encoder) & object pose error, noise 1\,cm / $10^\circ$ \\
Object input (decoder) & simulated point cloud (64 points), link features \\
Estimate, \modelC{} & refreshed every 16--50 steps, with its age \\
Action code & 16 dims $\times$ 16 levels (FSQ) \\
Encoder / decoder & MLP, 4096--2048--1024--512 \\
World model & MLP, $3\times4096$ \\
Imagined rollout & 32 steps (0.64 s), $\gamma=0.99$, $\lambda=0.95$ \\
Policy learning rate & $2\times10^{-4}$ \\
Reported checkpoint & 216M environment steps \\
\end{resulttable}

\NextTopic
\section{Experiments}\label{sec:experiments}

We ask how often \model{} completes an intent: given the full intent, against generalist trackers (Section~\ref{sec:main}) and on what that completion relies (Section~\ref{sec:why}); and given less, without finger trajectories (Section~\ref{sec:nofinger}) and with a stale, noisy object state (Section~\ref{sec:chunked}).
Fig.~\ref{fig:overview} summarizes completion across all conditions; Table~\ref{tab:main} reports the main baseline comparison and Appendix~\ref{app:results} lists the remaining tables.

\paperfigure{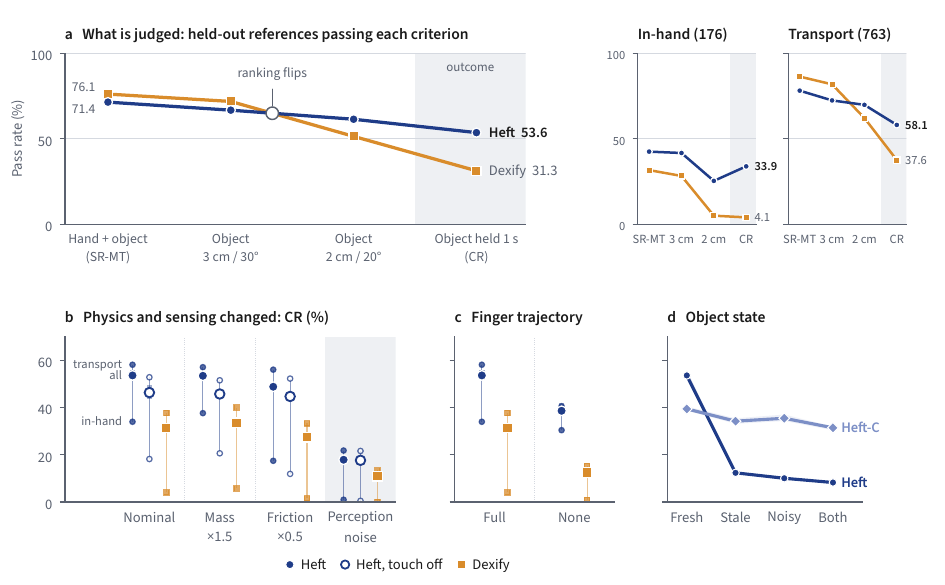}{Results of Section~\ref{sec:experiments}, one panel per subsection. (a) Held-out references passing each criterion of Section~\ref{sec:criteria}, from tracking (SR-MT) to completion (CR); right: in-hand and transport references. (b) CR with changed physics and sensing. (c) CR without the finger trajectory, where Dexify's finger residuals are anchored at the current joints. (d) CR with a stale or noisy object state. Large markers and lines: all references, mean and range over three training seeds; small markers: transport (upper) and in-hand (lower). Values other than nominal and full intent in (b) and (c) come from separate evaluations (Appendix~\ref{app:results}).}{}

\subsection{Setup}\label{sec:setup}

\paragraph{Hand and simulator.}
All experiments use the right Sharpa Wave hand, as in Dexify and POISE, with 22 finger joints and a controlled wrist, simulated in MuJoCo Warp 4.2.0 with joint position control at 50\,Hz and four physics substeps.
All methods share the same physical parameters; the wrist drive keeps each method's training bandwidth (8\,Hz for \model{} and PPO, 5\,Hz for Dexify and SuperMimic).

\paragraph{References and protocol.}
All methods train on the same 31,914 references (Table~\ref{tab:sources}).
We evaluate on 939 held-out references (210,867 frames), 176 in-hand references from POISE~\cite{lin2026poise} and 763 transport references, and on 1,013 references sampled from the training set by stratum (\emph{seen}).
We train three seeds each of \model{}, \modelC{} and Dexify and one of PPO and SuperMimic, execute every reference once under each of four evaluation seeds, and report the mean.

\paragraph{Baselines.}
All baselines are generalist trackers trained on the same references and physics.
\emph{PPO} stands in for FDR~\cite{lee2026flashdexretarget}, the model-free tracker that Dexify compares against.
\emph{SuperMimic}~\cite{liao2026supermimic} is the world-model recipe in the setting Dexify uses for it, reported at its best checkpoint.
\emph{Dexify}~\cite{wang2026dexify} uses its point-cloud policy; its training episodes end at the last reference frame, following its original protocol.
We report \model{}, \modelC{} and Dexify after 216M environment steps, PPO after 250M; \modelC{} appears only in Section~\ref{sec:chunked}.
Per-clip optimizers such as SPIDER~\cite{pan2025spider} would have to be rerun for every reference, and object-centric controllers plan the wrist from an object goal rather than receiving it; neither is included.

\subsection{Completion given the full intent}\label{sec:main}\label{sec:regimes}

\begin{resulttable}{main}{Tracking and completion on 939 held-out and 1,013 seen references (\%)}{lcccccc}
& \multicolumn{3}{c}{\textbf{Held-out}} & \multicolumn{3}{c}{\textbf{Seen}} \\
\cmidrule(lr){2-4}\cmidrule(l){5-7}
\textbf{Method} & \textbf{SR-MT} & \textbf{ND} & \textbf{CR} & \textbf{SR-MT} & \textbf{ND} & \textbf{CR} \\
\midrule
PPO (FDR proxy) & 23.8 & 43.4 & 11.1 & 26.8 & 36.1 & 10.4 \\
SuperMimic & 18.9 & 34.3 & 10.3 & 18.0 & 29.7 & 9.2 \\
Dexify & \textbf{76.1} & 77.2 & 31.3 & \textbf{82.6} & 81.9 & 33.6 \\
\midrule
\textbf{\model{}} & 71.4 & \textbf{79.1} & \textbf{53.6} & 80.4 & \textbf{84.3} & \textbf{61.2} \\
\end{resulttable}

\medskip

\model{} completes substantially more held-out references than any baseline: 53.6\% CR, compared with 31.3\% for Dexify (paired difference $+22.2$ points, 95\% CI $[+18.9, +25.5]$), 11.1\% for PPO and 10.3\% for SuperMimic (Table~\ref{tab:main}).
The lead holds for each training seed (51.8\% to 55.7\%) and on seen references (61.2\% vs.\ 33.6\%).

Which method passes more depends on what is judged (Fig.~\ref{fig:overview}a).
SR-MT, the criterion of retargeting, asks the hand and the object to follow the reference within loose bands, and Dexify passes it more often (76.1\% vs.\ 71.4\%).
Judging the object alone, over the same trajectory and without the 1\,s hold, keeps this order at 3\,cm / 30\textdegree{} (71.8\% vs.\ 66.7\%) but reverses it at 2\,cm / 20\textdegree{} (61.4\% vs.\ 51.4\%), and the threshold-free surface-point AUC10 also favors \model{} (80.5 vs.\ 73.9; Table~\ref{tab:accuracy}).
\model{} thus follows the object trajectory more closely rather than the hand pose, and its CR lead does not rest on the hold alone.

The two regimes fail differently (Tables~\ref{tab:regimes} and~\ref{tab:accuracy}).
On in-hand references, where the wrist is fixed and the fingers must reorient the object, \model{} leads Dexify on every metric: 42.5\% vs.\ 31.7\% SR-MT, 76.3\% vs.\ 41.6\% ND, 33.9\% vs.\ 4.1\% CR, and a median position error of 9.0 vs.\ 20.8\,mm on non-dropped clips.
On transport references, Dexify drops the object less often (ND 85.4\% vs.\ 79.7\%) but transports it with a larger steady-state offset (median 15.4 vs.\ 6.4\,mm on non-dropped clips), so it passes the 2\,cm / 20\textdegree{} band less often and completes fewer references (37.6\% vs.\ 58.1\%; Fig.~\ref{fig:completion}).

\paperfigure{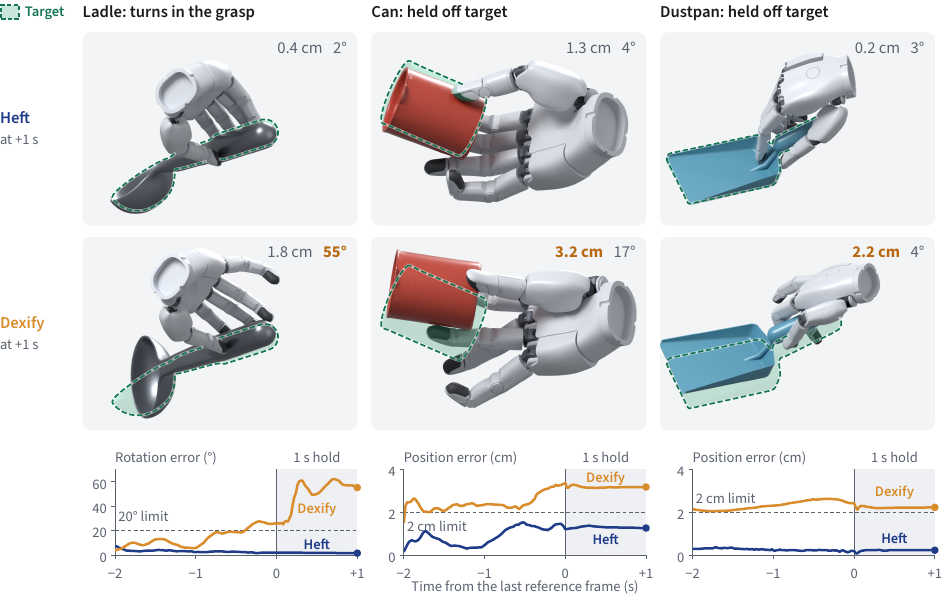}{Transport references that both methods track and finish with the object held in the air, 1\,s after the last reference frame. Dashed green: final reference pose; numbers: position and orientation error, bold where it fails CR. Bottom: that error over time. With Dexify, the ladle turns in the grasp, and the can and the dustpan are held steadily but more than 2\,cm off target.}{}

\subsection{What completion relies on}\label{sec:why}\label{sec:followcmd}

In-hand completion requires deviating from the finger command.
We keep \model{} fixed and replace its finger targets with targets that follow the finger command 100\,ms ahead whenever the task requires it; the replacement takes over on almost all in-hand references and on few transport references.
In-hand CR falls from 33.9\% to 9.7\%, while transport CR is unchanged (58.1\% to 57.9\%; Table~\ref{tab:intent}).

It also requires touch, since the intent does not say how to make contact.
Without touch, \model{} completes 18.2\% of in-hand references instead of 33.9\%, although it drops the object less often (ND 86.5\% instead of 76.3\%), consistent with holding the object rather than reorienting it (Fig.~\ref{fig:overview}b; Appendix~\ref{app:perturb}).

The lead persists when contact physics changes at test time.
A 1.5 times heavier object has little effect on either method (53.4\% and 33.6\% CR), and halving friction lowers \model{} to 48.8\% and Dexify to 27.4\%.

\subsection{Completion without finger trajectories}\label{sec:nofinger}\label{sec:intent}

Finger motion is the hardest part of an intent to obtain, because closely spaced fingers occlude each other and the object~\cite{liang2026dextercap,bytedance2025grdexter}.
We therefore remove the finger trajectory at test time and keep the wrist and object trajectories.
For \model{} the finger command is set to the current joint positions with zero velocity.
Dexify's finger actions are residuals on the reference joints; we anchor them at the current joints instead, which changes its action parameterization, so this condition serves only as a reference.
Neither method sees such intents in training, both control the fingers from the first step, and we use the 930 held-out references whose objects appear in training.
On in-hand references \model{}'s CR changes little (33.9\% to 30.4\%).
On transport references, where the fingers must first grasp an object on the table, \model{} declines further (58.1\% to 40.5\%) and is comparable to full-intent Dexify (37.6\%).
Overall, \model{} without finger trajectories completes 38.6\%, more than Dexify with them (31.3\%; Fig.~\ref{fig:overview}c); freezing the finger command at its first frame instead is worse (32.3\%; Table~\ref{tab:intent}).
In-hand completion thus depends little on the finger trajectory, while acquiring an object from the table still benefits from one.

\begin{resulttable}{intent}{\model{}'s CR under changed finger intent (\%). Full intent: Table~\ref{tab:main}}{lccc}
\textbf{Finger intent} & \textbf{All} & \textbf{In-hand} & \textbf{Transport} \\
\midrule
Full intent & 53.6 & 33.9 & 58.1 \\
Forced to follow the command & 48.8 & 9.7 & 57.9 \\
No finger trajectory & 38.6 & 30.4 & 40.5 \\
Frozen at the first frame & 32.3 & 25.6 & 33.9 \\
\end{resulttable}

\subsection{Completion with a stale, noisy state}\label{sec:chunked}

An upper-level model or a perception module supplies an object state that ages until its next refresh and carries the error of its source.
Noise on the observed object pose already lowers both methods sharply: with a per-axis error of 1\,cm and 10\textdegree{} that evolves as a first-order autoregressive process, \model{} completes 17.9\% and Dexify 10.9\% (Fig.~\ref{fig:overview}b; Appendix~\ref{app:perturb}).
We separate staleness from noise with the settings of Section~\ref{sec:state}, refreshing the state every step or every 16 to 50 steps, without pose error or with one draw of 1\,cm and 10\textdegree{} per refresh, while proprioception and touch stay current (Fig.~\ref{fig:overview}d, Table~\ref{tab:chunked}).
\model{}, trained on a state refreshed at every step, is robust to neither effect: its CR falls from 53.6\% to 12.3\% with a stale state, to 10.0\% with a noisy one and to 8.2\% with both.

\modelC{}, trained on stale, noisy states, retains 31.4\% CR under both, and 34.2\% and 35.4\% under staleness or noise alone, consistent with observing the hand through proprioception and touch between refreshes.
This robustness comes at a cost: given a fresh state, \modelC{} reaches 39.4\%, compared with 53.6\% for \model{}.
Under a stale, noisy state the remaining gap lies in in-hand references (4.2\% versus 33.9\% CR for \model{} with a fresh state), where the fingers secure the object but cannot place it precisely.
Dexify is not evaluated here: the question is whether a controller must be trained on the state it receives, a comparison within one method, and Dexify is trained and run on a fresh, noise-free state.

\NextTopic
\section{Limitations and Future Work}

\paragraph{No real hand yet.}
All results are in simulation.
\model{} reads object points from the simulator and is sensitive to their error (Section~\ref{sec:chunked}); on a real hand they must come from perception, as the noisy, infrequent estimate of \modelC{} already assumes.
Learned dynamics models have narrowed the reality gap for in-hand rotation~\cite{liu2025dexndm}; we will report real-hand results in future work.

\paragraph{Intents and evaluation scope.}
Intents here come from recorded hand--object references; stale states are simulated by holding a noisy estimate while the reference advances, not produced by a live upper-level model or perception module.
We always give the wrist trajectory and do not address goals that specify the object alone, and intents without finger trajectories are tested zero-shot rather than trained for.
We change physics only at test time and in a few ways (mass, friction, touch and pose noise; Appendix~\ref{app:perturb}), against a Dexify trained without physics randomization.
Training-time ablations of individual components, such as the contact-force world model and the FSQ bottleneck, remain future work, so our comparisons are between whole systems.
On transport references, reducing \model{}'s higher drop rate while preserving its sub-centimeter object precision is also an open direction.
We will connect \model{} to VLA and world action models that output hand and object motion~\cite{nvidia2026gr00t2,zhao2026dexwam,zhou2026touchwam}, so that it completes intents from a live upper-level source.

\section{Conclusion}
We train and judge a dexterous controller by what happens to the object, so that it completes what the intent leaves out.
\model{} encodes the reference relative to the current hand and object, sets joint targets from this code and the control history, and learns through a world model whose predicted contact forces supply touch.
Three lessons follow from our experiments.
Completion and object accuracy throughout the motion, not coarse tracking, separate controllers, and in-hand completion requires the fingers to deviate from the command.
A controller trained on full references can operate without the finger trajectory in hand, while acquiring an object from the table still benefits from one.
With a stale, noisy object state, what matters most is that the controller was trained on the state it receives.
Our tests use recorded references in simulation; control with real sensors and live upper-level sources remains untested.

\FloatBarrier
\bibliographystyle{plain}
\bibliography{references}

\begin{thebibliography}{10}

\bibitem{alexiev2026blindgrasp}
Alexander Alexiev, Tzu-Yuan Lin, Sang~Min Kim, Ho~Jae Lee, Yonghyeon Lee, and
  Sangbae Kim.
\newblock See to reach, feel to grasp: Learning a blind grasp reflex for
  anthropomorphic robotic hands.
\newblock {\em arXiv preprint arXiv:2609.31323}, 2026.

\bibitem{banerjee2025hot3d}
Prithviraj Banerjee, Sindi Shkodrani, Pierre Moulon, et~al.
\newblock {HOT3D}: Hand and object tracking in {3D} from egocentric multi-view
  videos.
\newblock In {\em IEEE/CVF Conference on Computer Vision and Pattern
  Recognition (CVPR)}, 2025.
\newblock arXiv:2411.19167.

\bibitem{black2024pi0}
Kevin Black, Noah Brown, Danny Driess, et~al.
\newblock $\pi_0$: A vision-language-action flow model for general robot
  control.
\newblock In {\em Robotics: Science and Systems (RSS)}, 2025.
\newblock arXiv:2410.24164.

\bibitem{black2025rtc}
Kevin Black, Manuel~Y. Galliker, and Sergey Levine.
\newblock Real-time execution of action chunking flow policies.
\newblock In {\em Advances in Neural Information Processing Systems}, 2025.

\bibitem{black2025trainrtc}
Kevin Black, Allen~Z. Ren, Michael Equi, and Sergey Levine.
\newblock Training-time action conditioning for efficient real-time chunking.
\newblock {\em arXiv preprint arXiv:2512.05964}, 2025.

\bibitem{bytedance2025grdexter}
{ByteDance Seed}.
\newblock {GR-Dexter} technical report.
\newblock {\em arXiv preprint arXiv:2512.24210}, 2025.

\bibitem{casas2026uhas}
Luis~Felipe Casas, Robert Teal, Wanxin Jin, Keval Shah, Yu~Xiang, and Abhijit
  Tadepalli.
\newblock Cross-embodiment robot manipulation via a unified hand action space.
\newblock {\em arXiv preprint arXiv:2607.03570}, 2026.

\bibitem{chen2026dexvitac}
Xitong Chen, Yifeng Pan, Min Li, and Xiaotian Ding.
\newblock {DexViTac}: Collecting human visuo-tactile-kinematic demonstrations
  for contact-rich dexterous manipulation.
\newblock {\em arXiv preprint arXiv:2603.17851}, 2026.

\bibitem{chen2024objectcentric}
Yuanpei Chen, Chen Wang, Yaodong Yang, and C.~Karen Liu.
\newblock Object-centric dexterous manipulation from human motion data.
\newblock In {\em Conference on Robot Learning (CoRL)}, 2024.
\newblock arXiv:2411.04005.

\bibitem{chi2024umi}
Cheng Chi, Zhenjia Xu, Chuer Pan, Eric Cousineau, Benjamin Burchfiel, Siyuan
  Feng, Russ Tedrake, and Shuran Song.
\newblock Universal manipulation interface: In-the-wild robot teaching without
  in-the-wild robots.
\newblock In {\em Robotics: Science and Systems}, 2024.

\bibitem{cui2026dexhoi}
Leiyao Cui, Lifang Liang, Lecheng Ruan, and Zihang Zhao.
\newblock {DexHOI}: A dataset of high-speed hand-object interactions for
  understanding and learning dexterous manipulation.
\newblock {\em arXiv preprint arXiv:2611.39826}, 2026.

\bibitem{dasari2023pgdm}
Sudeep Dasari, Abhinav Gupta, and Vikash Kumar.
\newblock Learning dexterous manipulation from exemplar object trajectories and
  pre-grasps.
\newblock In {\em IEEE International Conference on Robotics and Automation
  (ICRA)}, 2023.
\newblock arXiv:2209.11221.

\bibitem{feng2026pwam}
Zitong Feng, Jiayi Chen, Jiangran Lyu, Li~Yi, and He~Wang.
\newblock Dexterous in-hand reorientation via proprioceptive world action
  model.
\newblock {\em arXiv preprint arXiv:2612.30207}, 2026.

\bibitem{figure2025helix}
{Figure AI}.
\newblock Helix: A vision-language-action model for generalist humanoid
  control.
\newblock \url{https://figure.ai/news/helix}, 2025.

\bibitem{fu2026decal}
Yankai Fu, Ning Chen, Junkai Zhao, et~al.
\newblock {DeCAL}: Towards physically-grounded dexterous vision-language-action
  models via contact-aware latent co-imagination.
\newblock {\em arXiv preprint arXiv:2609.09119}, 2026.

\bibitem{georgiev2024ahac}
Ignat Georgiev, Krishnan Srinivasan, Jie Xu, et~al.
\newblock Adaptive horizon actor-critic for policy learning in contact-rich
  differentiable simulation.
\newblock {\em arXiv preprint arXiv:2405.17784}, 2024.

\bibitem{hafner2020dreamer}
Danijar Hafner, Timothy Lillicrap, Jimmy Ba, and Mohammad Norouzi.
\newblock Dream to control: Learning behaviors by latent imagination.
\newblock In {\em International Conference on Learning Representations (ICLR)},
  2020.
\newblock arXiv:1912.01603.

\bibitem{hafner2023dreamerv3}
Danijar Hafner, Jurgis Pasukonis, Jimmy Ba, and Timothy Lillicrap.
\newblock Mastering diverse domains through world models.
\newblock {\em arXiv preprint arXiv:2301.04104}, 2023.

\bibitem{huang2025sata}
Jialei Huang, Yang Ye, Yuanqing Gong, Xuezhou Zhu, Yang Gao, and Kaifeng Zhang.
\newblock Spatially-anchored tactile awareness for robust dexterous
  manipulation.
\newblock {\em arXiv preprint arXiv:2510.14647}, 2025.

\bibitem{jiang2026xlvla}
Guangqi Jiang, Yutong Liang, Jianglong Ye, et~al.
\newblock Cross-hand latent representation for vision-language-action models.
\newblock {\em arXiv preprint arXiv:2603.10158}, 2026.

\bibitem{kedia2026simtoolreal}
Kushal Kedia, Tyler Ga~Wei Lum, Jeannette Bohg, and C.~Karen Liu.
\newblock {SimToolReal}: An object-centric policy for zero-shot dexterous tool
  manipulation.
\newblock In {\em Robotics: Science and Systems (RSS)}, 2026.
\newblock arXiv:2602.16863.

\bibitem{lee2026flashdexretarget}
Kyungmin Lee, Sibeen Kim, Dongyoon Hwang, et~al.
\newblock {FlashDexRetarget}: Accelerating dexterous manipulation data
  generation through multi-motion retargeting.
\newblock {\em arXiv preprint arXiv:2610.01849}, 2026.

\bibitem{lee2024vqbet}
Seungjae Lee, Yibin Wang, Haritheja Etukuru, H.~Jin Kim, Nur Muhammad~Mahi
  Shafiullah, and Lerrel Pinto.
\newblock Behavior generation with latent actions.
\newblock In {\em International Conference on Machine Learning (ICML)}, 2024.

\bibitem{li2025maniptrans}
Kailin Li, Puhao Li, Tengyu Liu, et~al.
\newblock {ManipTrans}: Efficient dexterous bimanual manipulation transfer via
  residual learning.
\newblock In {\em IEEE/CVF Conference on Computer Vision and Pattern
  Recognition (CVPR)}, 2025.
\newblock arXiv:2503.21860.

\bibitem{liang2026contrack}
Yutong Liang, Quanquan Peng, Ri-Zhao Qiu, and Xiaolong Wang.
\newblock {ConTrack}: Constrained hand motion tracking with adaptive trade-off
  control.
\newblock {\em arXiv preprint arXiv:2606.03177}, 2026.

\bibitem{liang2026dextercap}
Yutong Liang, Shiyi Xu, Yulong Zhang, Bowen Zhan, He~Zhang, and Libin Liu.
\newblock {DexterCap}: Affordable and automated capture of complex hand-object
  interactions.
\newblock {\em Computer Graphics Forum (Eurographics)}, 45(2), 2026.

\bibitem{liao2026supermimic}
Qiayuan Liao, Yiyang Shao, Junfeng Long, et~al.
\newblock {SuperMimic}: Scaling humanoid whole-body control with one
  differentiable world model.
\newblock In {\em Conference on Robot Learning (CoRL)}, 2026.
\newblock arXiv:2610.28480.

\bibitem{lin2026poise}
Junxiao Lin, Tianyue Wu, Jie Yin, et~al.
\newblock {POISE}: Learning in-hand object reaching to general {6D} poses.
\newblock {\em arXiv preprint arXiv:2609.13761}, 2026.

\bibitem{liu2025dextrack}
Xueyi Liu, Jianibieke Adalibieke, Qianwei Han, Yuzhe Qin, and Li~Yi.
\newblock {DexTrack}: Towards generalizable neural tracking control for
  dexterous manipulation from human references.
\newblock In {\em International Conference on Learning Representations (ICLR)},
  2025.

\bibitem{liu2025dexndm}
Xueyi Liu, He~Wang, and Li~Yi.
\newblock {DexNDM}: Closing the reality gap for dexterous in-hand rotation via
  joint-wise neural dynamics model.
\newblock {\em arXiv preprint arXiv:2510.08556}, 2025.

\bibitem{liu2026gott}
Yulin Liu, Lai Wei, Yen-Jen Wang, et~al.
\newblock {GOTT}: Object-centric dexterous manipulation with a reusable
  cross-embodiment primitive.
\newblock {\em arXiv preprint arXiv:2610.03861}, 2026.

\bibitem{liu2024taco}
Yun Liu, Haolin Yang, Xu~Si, et~al.
\newblock {TACO}: Benchmarking generalizable bimanual tool-{ACtion}-object
  understanding.
\newblock {\em arXiv preprint arXiv:2401.08399}, 2024.

\bibitem{liu2026tacmimic}
Zhaoyang Liu, Shutong Ding, Panxin Tao, Yimiao Zhou, Jingya Wang, and Ye~Shi.
\newblock {TacMimic}: Tactile-aware world model is all you need for dexterous
  hand-object tracking control.
\newblock {\em arXiv preprint arXiv:2612.30622}, 2026.

\bibitem{luo2024omnigrasp}
Zhengyi Luo, Jinkun Cao, Sammy Christen, et~al.
\newblock {Omnigrasp}: Grasping diverse objects with simulated humanoids.
\newblock In {\em Advances in Neural Information Processing Systems (NeurIPS)},
  2024.
\newblock arXiv:2407.11385.

\bibitem{luo2024pulse}
Zhengyi Luo, Jinkun Cao, Josh Merel, et~al.
\newblock Universal humanoid motion representations for physics-based control.
\newblock In {\em International Conference on Learning Representations (ICLR)},
  2024.
\newblock arXiv:2310.04582.

\bibitem{luo2025sonic}
Zhengyi Luo, Ye~Yuan, Tingwu Wang, et~al.
\newblock {SONIC}: Supersizing motion tracking for natural humanoid whole-body
  control.
\newblock {\em Science Robotics}, 11(117):eaed4592, 2026.
\newblock arXiv:2511.07820.

\bibitem{luo2026dexmimic}
Zhexi Luo, Zhixuan Xu, Rui Yang, et~al.
\newblock {DexMimic}: A generalist dexterous hand-object tracking policy via
  value-guided reset allocation.
\newblock {\em arXiv preprint arXiv:2610.19089}, 2026.

\bibitem{mandi2025dexmachina}
Zhao Mandi, Yifan Hou, Dieter Fox, Yashraj Narang, Ajay Mandlekar, and Shuran
  Song.
\newblock {DexMachina}: Functional retargeting for bimanual dexterous
  manipulation.
\newblock In {\em International Conference on Machine Learning (ICML)}, 2026.

\bibitem{mentzer2023fsq}
Fabian Mentzer, David Minnen, Eirikur Agustsson, and Michael Tschannen.
\newblock Finite scalar quantization: {VQ-VAE} made simple.
\newblock {\em arXiv preprint arXiv:2309.15505}, 2023.

\bibitem{nvidia2026gr00t2}
{NVIDIA}.
\newblock {GR00T} 2: Scaling robot foundation models for generalization,
  dexterity, and adaptation.
\newblock \url{https://research.nvidia.com/labs/gear/gr00t-2}, 2026.
\newblock White paper.

\bibitem{openai2018dexterous}
{OpenAI}, Marcin Andrychowicz, Bowen Baker, et~al.
\newblock Learning dexterous in-hand manipulation.
\newblock {\em arXiv preprint arXiv:1808.00177}, 2018.

\bibitem{pan2025spider}
Chaoyi Pan, Changhao Wang, Haozhi Qi, et~al.
\newblock {SPIDER}: Scalable physics-informed dexterous retargeting.
\newblock {\em arXiv preprint arXiv:2511.09484}, 2025.

\bibitem{peng2022ase}
Xue~Bin Peng, Yunrong Guo, Lina Halper, Sergey Levine, and Sanja Fidler.
\newblock {ASE}: Large-scale reusable adversarial skill embeddings for
  physically simulated characters.
\newblock {\em arXiv preprint arXiv:2205.01906}, 2022.

\bibitem{pertsch2025fast}
Karl Pertsch, Kyle Stachowicz, Brian Ichter, et~al.
\newblock {FAST}: Efficient action tokenization for vision-language-action
  models.
\newblock {\em arXiv preprint arXiv:2501.09747}, 2025.

\bibitem{intelligence2025pi05}
{Physical Intelligence}, Kevin Black, Noah Brown, et~al.
\newblock $\pi_{0.5}$: a vision-language-action model with open-world
  generalization.
\newblock {\em arXiv preprint arXiv:2504.16054}, 2025.

\bibitem{ping2026dexarena}
Haonan Ping, Jianshu Hu, Yimin Wang, Yi~Zhu, Pai Liang, et~al.
\newblock {DexArena}: A unified benchmark for long-horizon dexterous
  manipulation.
\newblock {\em arXiv preprint arXiv:2611.02629}, 2026.

\bibitem{qi2022hora}
Haozhi Qi, Ashish Kumar, Roberto Calandra, Yi~Ma, and Jitendra Malik.
\newblock In-hand object rotation via rapid motor adaptation.
\newblock In {\em Conference on Robot Learning (CoRL)}, 2022.

\bibitem{qi2023rotateit}
Haozhi Qi, Brent Yi, Sudharshan Suresh, et~al.
\newblock General in-hand object rotation with vision and touch.
\newblock In {\em Conference on Robot Learning (CoRL)}, 2023.

\bibitem{santello1998synergies}
Marco Santello, Martha Flanders, and John~F. Soechting.
\newblock Postural hand synergies for tool use.
\newblock {\em Journal of Neuroscience}, 18(23):10105--10115, 1998.

\bibitem{suh2025contacttrust}
H.~J.~Terry Suh, Tao Pang, Tong Zhao, and Russ Tedrake.
\newblock Dexterous contact-rich manipulation via the contact trust region.
\newblock {\em International Journal of Robotics Research}, 2025.

\bibitem{suh2022differentiable}
H.~J.~Terry Suh, Max Simchowitz, Kaiqing Zhang, and Russ Tedrake.
\newblock Do differentiable simulators give better policy gradients?
\newblock In {\em International Conference on Machine Learning (ICML)}, 2022.
\newblock arXiv:2202.00817.

\bibitem{tessler2024maskedmimic}
Chen Tessler, Yunrong Guo, Ofir Nabati, Gal Chechik, and Xue~Bin Peng.
\newblock {MaskedMimic}: Unified physics-based character control through masked
  motion inpainting.
\newblock {\em ACM Transactions on Graphics (Proc. SIGGRAPH Asia)}, 2024.

\bibitem{vandenoord2017vqvae}
Aaron van~den Oord, Oriol Vinyals, and Koray Kavukcuoglu.
\newblock Neural discrete representation learning.
\newblock {\em arXiv preprint arXiv:1711.00937}, 2017.

\bibitem{wang2026dexify}
Tenghui Wang, Kaiwen Song, Kerui Ren, et~al.
\newblock {Dexify}: Dexterous hand--object retargeting made easy with a
  differentiable world model.
\newblock {\em arXiv preprint arXiv:2611.41056}, 2026.

\bibitem{xu2022shac}
Jie Xu, Viktor Makoviychuk, Yashraj Narang, et~al.
\newblock Accelerated policy learning with parallel differentiable simulation.
\newblock In {\em International Conference on Learning Representations (ICLR)},
  2022.
\newblock arXiv:2204.07137.

\bibitem{xu2025dexumi}
Mengda Xu, Han Zhang, Yifan Hou, Zhenjia Xu, Linxi Fan, Manuela Veloso, and
  Shuran Song.
\newblock {DexUMI}: Using human hand as the universal manipulation interface
  for dexterous manipulation.
\newblock {\em arXiv preprint arXiv:2505.21864}, 2025.

\bibitem{yang2026dexmimicanything}
Han Yang, Jielin Wu, Liang Heng, et~al.
\newblock {DexMimicAnything}: Learning generalizable in-hand manipulation
  skills from human demonstrations.
\newblock {\em arXiv preprint arXiv:2611.39288}, 2026.

\bibitem{yin2023rotating}
Zhao-Heng Yin, Binghao Huang, Yuzhe Qin, Qifeng Chen, and Xiaolong Wang.
\newblock Rotating without seeing: Towards in-hand dexterity through touch.
\newblock {\em arXiv preprint arXiv:2303.10880}, 2023.

\bibitem{yu2026dexengine}
Wongyun Yu, Honggeun Kim, Donguk Lee, Minchan Kim, Kyoung~Whan Choe, and Minsu
  Cho.
\newblock {DexEngine}: Scaling human demonstrations into physically executable
  whole-robot data.
\newblock {\em arXiv preprint arXiv:2611.33579}, 2026.

\bibitem{zhan2024oakink2}
Xinyu Zhan, Lixin Yang, Yifei Zhao, et~al.
\newblock {OakInk2}: A dataset of bimanual hands-object manipulation in complex
  task completion.
\newblock In {\em IEEE/CVF Conference on Computer Vision and Pattern
  Recognition (CVPR)}, 2024.
\newblock arXiv:2403.19417.

\bibitem{zhang2026dexora}
Zongzheng Zhang, Jingrui Pang, Zhuo Yang, et~al.
\newblock {Dexora}: Open-source {VLA} for high-{DoF} bimanual dexterity.
\newblock {\em arXiv preprint arXiv:2605.18722}, 2026.

\bibitem{zhao2026dexwam}
Ruowen Zhao, Rongxu Cui, Jingrui Pang, et~al.
\newblock {DexWAM}: Learning general dexterous world action model from
  egocentric human data.
\newblock {\em arXiv preprint arXiv:2612.09718}, 2026.

\bibitem{zhou2026touchworld}
Jianyi Zhou, Feiyang Hong, Yunhao Li, et~al.
\newblock {TouchWorld}: A predictive and reactive tactile foundation model for
  dexterous manipulation.
\newblock {\em arXiv preprint arXiv:2607.07287}, 2026.

\bibitem{zhou2026touchwam}
Jianyi Zhou, Yunhao Li, Jiangbo Pei, et~al.
\newblock {TouchWAM}: Unification unlocks scale for tactile dexterous world
  action models.
\newblock {\em arXiv preprint arXiv:2612.09653}, 2026.

\bibitem{zhu2026highdof}
Junlei Zhu, Shenzhe Yao, Chaogui Huang, et~al.
\newblock Towards high-{DoF} dexterous manipulation through {VLA}
  post-training.
\newblock {\em arXiv preprint arXiv:2609.19666}, 2026.

\end{thebibliography}

\clearpage
\appendix
\section{Failure Tests}\label{app:failures}

Each trial begins with a 0.2\,s preparation in which the hand follows the reference, skipped when the object starts in the air; the policy then takes over.
A \emph{rejected hand-over} is a trial that fails before the policy takes control: the grasp is lost during preparation, or at the hand-over frame the object is already outside the workspace or more than 15\,cm from the reference.
After the hand-over, the object \emph{leaves the workspace} when it exits a sphere of object-specific radius around the palm or wrist mount, or, for references that start on a table, when it is more than 0.65\,m horizontally from the scene origin or 5\,cm below the table surface.
A \emph{lost grasp} is tested only on frames where the reference implies a grasp: the reference hand is within 1\,cm of the object, or, for table references, the reference object is lifted at least 2\,cm.
On these frames it fires immediately when the nearest point of the hand is more than 3\,cm from the object, and after six consecutive frames (0.12\,s) in which the total contact force on the hand stays below $0.2\,mg$, clamped to 5--50\,mN, with $m$ the object mass; for table references, an object resting on the table or more than 3\,cm below its reference height also counts as unsupported.
A trial also stops early when the object position deviates from the reference by more than 15\,cm; this fails CR but not ND.
All methods use the same tests.
With three frames instead of six, ND falls by 5.7 points for \model{} and 5.4 for Dexify, SR-MT by under one point, and CR by at most 2.4, preserving all directions.

\section{Training Details}\label{app:training}

Table~\ref{tab:sources} lists the training references by source, Table~\ref{tab:rewards} the reward terms and Table~\ref{tab:randomization} the physical randomization.
Wrist terms apply only to references with a moving wrist, and table terms only to references that start on a table.
Physical parameters and sensor noise start at 30\% of their full deviation from nominal and reach the ranges below between 20 and 60 million environment steps; external pushes start at zero.
At full strength we add noise with standard deviation 0.03 to normalized tactile readings and drop each reading with probability 0.10.
During the hold a lost grasp is confirmed after 3 frames instead of 6, and in imagination the failure tests are smoothed so that $d_t$ is differentiable.
Episodes start at frame 0 with probability 0.3 and otherwise at a later frame, weighted towards parts of references with low return; with probability 0.9, a later start restores one of four simulator states saved at that part of the reference, kept only if tracking stayed close for 15 steps after saving.
\begin{resulttable}{sources}{Training references by source}{lrrr}
\textbf{Source} & \textbf{Clips} & \textbf{Share (\%)} & \textbf{Sampling (\%)} \\
\midrule
DexEngine~\cite{yu2026dexengine} & 11,236 & 35.21 & 45.19 \\
POISE~\cite{lin2026poise} & 10,034 & 31.44 & 12.00 \\
Dexify~\cite{wang2026dexify} & 6,569 & 20.58 & 26.42 \\
DexArena~\cite{ping2026dexarena} & 1,458 & 4.57 & 5.86 \\
OakInk2~\cite{zhan2024oakink2}$^\dagger$ & 1,085 & 3.40 & 4.36 \\
HOT3D, Quest~3~\cite{banerjee2025hot3d}$^\dagger$ & 623 & 1.95 & 2.51 \\
TACO~\cite{liu2024taco}$^\dagger$ & 454 & 1.42 & 1.83 \\
HOT3D, Aria~\cite{banerjee2025hot3d}$^\dagger$ & 403 & 1.26 & 1.62 \\
DexHOI~\cite{cui2026dexhoi} & 52 & 0.16 & 0.21 \\
\midrule
Total & 31,914 & 100 & 100 \\
\end{resulttable}
\par\smallskip
{\small $^\dagger$Retargeted with a different pipeline from the corresponding datasets in DexEngine.\par}

\medskip
\begin{resulttable}{rewards}{Reward terms of \model{}. Gaussian terms have the form $w\exp(-(e/\sigma)^2)$}{llll}
\textbf{Group} & \textbf{Term} & \textbf{Weight} & \textbf{Scale} \\
\midrule
Object & position & 0.5 & 5\,cm \\
 & orientation & 0.5 & $45^\circ$ \\
 & fine position, fine orientation & 0.25 each & 1\,cm, $15^\circ$ \\
 & point cloud match & 1.0 & 5.5\,cm, nearest 3 within 5.8\,cm \\
 & rotation & 2.0 & $\exp(-\text{angle})$ \\
 & linear, angular velocity & 1.0 each & 0.2\,m/s, 1.5\,rad/s \\
\midrule
Hand & finger joints & 0.1 & 0.1\,rad \\
 & fingertips & 0.5 (0.1 in grasp) & 2.5\,cm (1.5\,cm margin in grasp) \\
 & fingertip bound & 0.3 & 1\,cm \\
 & support, internal force & 0.3, 0.1 & -- \\
 & no push, release & 0.2, 0.2 & -- \\
\midrule
Wrist & position, orientation & 0.15 each & $\exp(-10\,d)$, $\exp(-3\,\text{angle})$ \\
 & offset rate & $-10$ & 1\,cm, 0.1\,rad \\
\midrule
Penalty & target rate & $-0.1$ & 0.05\,rad, jerk weight 0.25 \\
 & joint load & $-0.1$ & PD torque over effort limit \\
\end{resulttable}

\medskip
\begin{resulttable}{randomization}{Physical randomization at full strength; scale factors multiply the nominal value}{ll}
\textbf{Parameter} & \textbf{Range} \\
\midrule
Sliding, torsional friction & $\times[0.7,1.3]$, $\times[0.5,2.0]$ \\
Contact time constant, damping & $\times[1.0,2.0]$, $\times[0.8,1.2]$ \\
Contact impedance width, minimum & $\times[1.0,2.0]$, $\times[0.5,1.0]$ \\
Object mass & $\times[0.8,1.2]$ \\
Object center of mass & up to 1\,cm axial, 0.5\,mm radial \\
Joint stiffness, damping & $\times[0.9,1.1]$, $\times[0.8,1.1]$ \\
Joint effort limit, armature, friction & $\times[0.7,1.05]$, $\times[0.75,1.3]$, $\times[0.5,1.5]$ \\
Joint encoder bias & 5\,mrad \\
Joint position, velocity noise & 5\,mrad, 0.05\,rad/s \\
Object pushes & 0.2--0.5 $mg$, 100\,rad/s$^2$; 0.2--0.4\,s every 0.5--1.2\,s \\
Fingertip pushes & 0.1--0.3\,s, every 0.5--1.5\,s \\
\end{resulttable}

\section{Detailed Results}\label{app:results}

Tables~\ref{tab:regimes}--\ref{tab:chunked} list the detailed results supporting Section~\ref{sec:experiments}.
Since conditions were evaluated separately, on varying GPUs and partly with their own evaluator settings, and repeated nominal evaluations differ by up to about 3 points of CR, we quote Table~\ref{tab:main} wherever the unchanged controller appears.
\begin{resulttable}{regimes}{In-hand and transport references on Sharpa Wave (\%)}{llcccccc}
& & \multicolumn{3}{c}{\textbf{In-hand}} & \multicolumn{3}{c}{\textbf{Transport}} \\
\cmidrule(lr){3-5}\cmidrule(l){6-8}
& \textbf{Method} & \textbf{SR-MT} & \textbf{ND} & \textbf{CR} & \textbf{SR-MT} & \textbf{ND} & \textbf{CR} \\
\midrule
\multirow{4}{*}{\rotatebox{90}{\footnotesize Held-out}}
& PPO (FDR proxy) & 0.0 & \textbf{77.1} & 0.0 & 29.3 & 35.6 & 13.7 \\
& SuperMimic & 0.0 & 27.0 & 0.0 & 23.3 & 36.0 & 12.6 \\
& Dexify & 31.7 & 41.6 & 4.1 & \textbf{86.3} & \textbf{85.4} & 37.6 \\
& \textbf{\model{}} & \textbf{42.5} & 76.3 & \textbf{33.9} & 78.1 & 79.7 & \textbf{58.1} \\
\midrule
\multirow{4}{*}{\rotatebox{90}{\footnotesize Seen}}
& PPO (FDR proxy) & 0.0 & \textbf{75.3} & 0.0 & 29.4 & 32.3 & 11.4 \\
& SuperMimic & 0.0 & 25.3 & 0.0 & 19.7 & 30.1 & 10.0 \\
& Dexify & 29.4 & 35.7 & 3.2 & \textbf{87.7} & \textbf{86.3} & 36.5 \\
& \textbf{\model{}} & \textbf{37.9} & 72.6 & \textbf{32.4} & 84.5 & 85.4 & \textbf{64.0} \\
\end{resulttable}

Table~\ref{tab:accuracy} evaluates object accuracy over the reference trajectory alone.
Following each metric's definition in the evaluator, the threshold pass rates and the median error average from 0.25\,s to the last reference frame, whereas AUC10 averages per-frame surface-point ADD from frame 0.
Across all references, \model{} achieves a non-dropped median position error of 6.9\,mm, compared with 16.2\,mm for Dexify, reverses the ordering at 2\,cm / 20\textdegree{} (61.4\% vs.\ 51.4\%), and leads AUC10 in every regime (80.5 vs.\ 73.9 overall).
\begin{resulttable}{accuracy}{Object accuracy over the reference trajectory, without the hold (939 held-out references). Bands: no failure and mean object error within the threshold (\%); median: object position error on non-dropped clips; AUC10: surface-point accuracy over all clips (\%)}{llcccc}
\textbf{References} & \textbf{Method} & \textbf{3\,cm / 30\textdegree{}} & \textbf{2\,cm / 20\textdegree{}} & \textbf{Med.\ pos.\ (mm)} & \textbf{AUC10} \\
\midrule
\multirow{2}{*}{All (939)}
& Dexify & \textbf{71.8} & 51.4 & 16.2 & 73.9 \\
& \textbf{\model{}} & 66.7 & \textbf{61.4} & \textbf{6.9} & \textbf{80.5} \\
\midrule
\multirow{2}{*}{In-hand (176)}
& Dexify & 28.3 & 5.1 & 20.8 & 49.8 \\
& \textbf{\model{}} & \textbf{41.7} & \textbf{25.4} & \textbf{9.0} & \textbf{73.5} \\
\midrule
\multirow{2}{*}{Transport (763)}
& Dexify & \textbf{81.8} & 62.1 & 15.4 & 79.5 \\
& \textbf{\model{}} & 72.4 & \textbf{69.8} & \textbf{6.4} & \textbf{82.1} \\
\end{resulttable}

\medskip
\begin{resulttable}{followcmd}{Finger targets of \model{} replaced by command-following targets (\%; $\Delta$ in points)}{lccccccccc}
& \multicolumn{3}{c}{\textbf{SR-MT}} & \multicolumn{3}{c}{\textbf{ND}} & \multicolumn{3}{c}{\textbf{CR}} \\
\cmidrule(lr){2-4}\cmidrule(lr){5-7}\cmidrule(l){8-10}
\textbf{References} & \textbf{\model{}} & \textbf{Forced} & \textbf{$\Delta$} & \textbf{\model{}} & \textbf{Forced} & \textbf{$\Delta$} & \textbf{\model{}} & \textbf{Forced} & \textbf{$\Delta$} \\
\midrule
Held-out, all & 71.4 & 64.2 & $-$7.2 & 79.1 & 74.9 & $-$4.2 & 53.6 & 48.8 & $-$4.8 \\
Held-out, in-hand & 42.5 & 6.7 & $-$35.8 & 76.3 & 55.0 & $-$21.3 & 33.9 & 9.7 & $-$24.3 \\
Held-out, transport & 78.1 & 77.5 & $-$0.6 & 79.7 & 79.5 & $-$0.2 & 58.1 & 57.9 & $-$0.2 \\
\midrule
Seen, in-hand & 37.9 & 5.0 & $-$33.0 & 72.6 & 47.2 & $-$25.4 & 32.4 & 8.2 & $-$24.2 \\
Seen, transport & 84.5 & 83.8 & $-$0.7 & 85.4 & 84.5 & $-$0.9 & 64.0 & 62.9 & $-$1.1 \\
\end{resulttable}

\medskip
\begin{resulttable}{nofinger}{Intents without finger trajectories on the 930 held-out references whose objects appear in training (\%). None: finger command set to the current joints; first: frozen at its first frame; full: Table~\ref{tab:main}}{llccccc}
& & \multicolumn{2}{c}{\textbf{Dexify}} & \multicolumn{3}{c}{\textbf{\model{}}} \\
\cmidrule(lr){3-4}\cmidrule(l){5-7}
& \textbf{References} & \textbf{Full} & \textbf{None} & \textbf{Full} & \textbf{None} & \textbf{First} \\
\midrule
\multirow{3}{*}{\textbf{SR-MT}}
& All & 76.1 & 59.7 & 71.4 & 58.7 & 55.0 \\
& In-hand & 31.7 & 11.9 & 42.5 & 39.5 & 35.2 \\
& Transport & 86.3 & 70.8 & 78.1 & 63.2 & 59.6 \\
\midrule
\multirow{3}{*}{\textbf{ND}}
& All & 77.2 & 65.3 & 79.1 & 65.8 & 60.1 \\
& In-hand & 41.6 & 35.5 & 76.3 & 74.6 & 78.5 \\
& Transport & 85.4 & 72.3 & 79.7 & 63.7 & 55.8 \\
\midrule
\multirow{3}{*}{\textbf{CR}}
& All & 31.3 & 12.5 & 53.6 & 38.6 & 32.3 \\
& In-hand & 4.1 & 0.8 & 33.9 & 30.4 & 25.6 \\
& Transport & 37.6 & 15.2 & 58.1 & 40.5 & 33.9 \\
\end{resulttable}

\medskip
\begin{resulttable}{chunked}{Stale and noisy hand--object state on 939 held-out references (\%). Noisy: one 1\,cm / $10^\circ$ pose error per refresh; three training seeds each; first row: Table~\ref{tab:main}}{llrrrr}
\textbf{Method} & \textbf{State} & \textbf{SR-MT} & \textbf{ND} & \textbf{CR} & \textbf{CR, in-hand} \\
\midrule
\model{} & every step, noise-free & 71.4 & 79.1 & 53.6 & 33.9 \\
 & every 16--50 steps, noise-free & 32.9 & 40.4 & 12.3 & 0.0 \\
 & every step, noisy & 33.3 & 42.3 & 10.0 & 1.6 \\
 & every 16--50 steps, noisy & 25.5 & 36.8 & 8.2 & 0.0 \\
\midrule
\modelC{} & every step, noise-free & 65.3 & 75.2 & 39.4 & 15.6 \\
 & every 16--50 steps, noise-free & 61.9 & 74.4 & 34.2 & 7.8 \\
 & every step, noisy & 62.9 & 72.7 & 35.4 & 8.5 \\
 & every 16--50 steps, noisy & 60.5 & 73.7 & 31.4 & 4.2 \\
\end{resulttable}

\section{Physical and Sensing Changes}\label{app:perturb}

We change the physics or the observed object pose at test time, with the same references and evaluation seeds for all methods (Table~\ref{tab:perturb}).
\emph{Mass} scales the object mass by 1.5; \emph{friction} halves the friction of the object and the fingertips; \emph{training noise} adds each method's own training observation noise; \emph{perception noise} adds to every object pose the policy observes a per-axis error of 1\,cm and 10\textdegree{} that evolves as a first-order autoregressive process with coefficient 0.95 at 50\,Hz, unlike the one draw per refresh of Table~\ref{tab:chunked}.
\emph{Touch off} sets the tactile input of \model{} to zero.
Dexify is trained without randomization of mass, friction, contact compliance or finger gains and without pushes, but with observation and action noise.
\begin{resulttable}{perturb}{Test-time changes to physics and sensing on 939 held-out references (\%; SR-MT / ND / CR). Nominal rows of \model{} and Dexify: Table~\ref{tab:main}}{llccc}
& & \textbf{All} & \textbf{In-hand} & \textbf{Transport} \\
\textbf{Condition} & \textbf{Method} & & & \\
\midrule
Nominal & \model{} & 71.4 / 79.1 / 53.6 & 42.5 / 76.3 / 33.9 & 78.1 / 79.7 / 58.1 \\
 & \model{}, touch off & 67.2 / 79.2 / 46.3 & 25.1 / 86.5 / 18.2 & 76.9 / 77.5 / 52.8 \\
 & Dexify & 76.1 / 77.2 / 31.3 & 31.7 / 41.6 / 4.1 & 86.3 / 85.4 / 37.6 \\
\midrule
Mass $\times1.5$ & \model{} & 71.9 / 78.9 / 53.4 & 46.1 / 80.3 / 37.6 & 77.9 / 78.5 / 57.1 \\
 & \model{}, touch off & 67.1 / 78.0 / 45.7 & 27.5 / 88.6 / 20.6 & 76.3 / 75.6 / 51.5 \\
 & Dexify & 77.7 / 78.3 / 33.6 & 39.2 / 50.5 / 5.7 & 86.5 / 84.7 / 40.0 \\
\midrule
Friction $\times0.5$ & \model{} & 64.3 / 70.8 / 48.8 & 24.2 / 58.2 / 17.4 & 73.5 / 73.7 / 56.0 \\
 & \model{}, touch off & 62.9 / 72.4 / 44.7 & 16.9 / 71.3 / 11.9 & 73.6 / 72.7 / 52.2 \\
 & Dexify & 63.1 / 63.7 / 27.4 & 9.8 / 18.8 / 1.5 & 75.5 / 74.1 / 33.3 \\
\midrule
Training noise & \model{} & 71.3 / 79.3 / 53.3 & 41.0 / 76.1 / 32.7 & 78.3 / 80.1 / 58.0 \\
 & \model{}, touch off & 66.8 / 78.8 / 45.8 & 23.3 / 85.8 / 17.0 & 76.9 / 77.1 / 52.4 \\
 & Dexify & 76.4 / 77.2 / 31.5 & 31.9 / 40.8 / 4.0 & 86.7 / 85.6 / 37.9 \\
\midrule
Perception noise & \model{} & 50.8 / 54.7 / 17.9 & 12.9 / 46.4 / 0.9 & 59.6 / 56.6 / 21.8 \\
 & \model{}, touch off & 47.3 / 52.2 / 17.6 & 9.0 / 58.1 / 0.5 & 56.1 / 50.8 / 21.6 \\
 & Dexify & 41.1 / 44.4 / 10.9 & 1.3 / 16.9 / 0.0 & 50.3 / 50.7 / 13.4 \\
\end{resulttable}

\end{document}